%% file: Main.tex
\documentclass[conference]{Format/IEEEtran}
\IEEEoverridecommandlockouts    

\usepackage{times}
\usepackage[numbers]{natbib}    

\usepackage{amsmath}
\usepackage{amssymb}

\usepackage{graphicx}           
\usepackage{booktabs}           
\usepackage[table]{xcolor}      
\usepackage{pifont}             
\usepackage{caption}            
\newcommand{\seen}{\cellcolor{gray!20}}

\usepackage[normalem]{ulem}     

\usepackage[bookmarks=true]{hyperref}

\begin{document}

\title{Unifying Humanoid Motion Tracking and Generation via Dynamics-Embedded Flow Matching}


\author{Dongyun Kang$^{*1}$, Sowoo Lee$^{*1}$, Ahmed Hamza Dahioui$^{1}$, Seungbin Oh$^{1}$, Sehoon Ha$^{2}$, and Hae-Won Park$^{1}$%
\thanks{$^{*}$Equal contribution.}%
\thanks{$^{1}$KAIST, $^{2}$Georgia Institute of Technology.}%
\thanks{Project page: \url{https://kdyun0118.github.io/dynaflow-plus/}}%
}

\IEEEaftertitletext{%
    \noindent
    \begin{minipage}{\textwidth}
        \centering
        \includegraphics[width=0.98\linewidth]{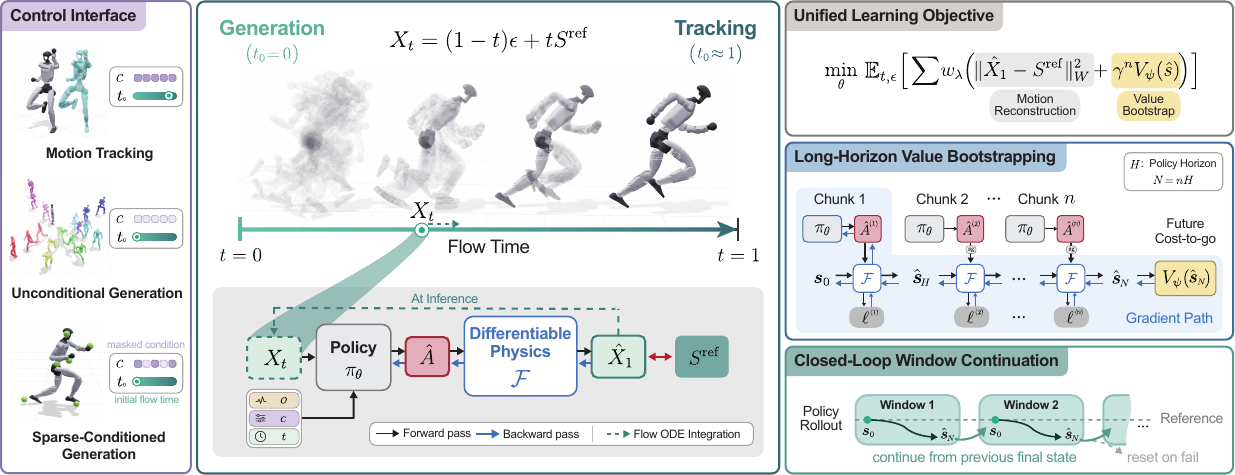}
        \captionof{figure}{Overview of the proposed framework.
        Our unified learning objective enables a single policy to jointly acquire motor skills (tracking at $t \to 1$) and a generative behavior prior (generation from $t = 0$) in one stage, supporting diverse control modes.
        Long-horizon value bootstrapping and closed-loop window continuation scale this formulation to large-scale humanoid control.
        }
        \label{fig:overview}
    \end{minipage}
    \vspace{0.5em}
}

\maketitle

\begin{abstract}
While motion tracking has advanced humanoid whole-body control, versatile control further requires generative capabilities to produce behaviors from sparse or even absent specifications.
Existing methods build these capabilities through fragmented, multi-stage designs, such as hierarchical planner--tracker pipelines or expert--student distillation, which introduce planning--execution or expert--student gaps that require additional alignment stages to mitigate.
Our key insight is that embedding differentiable dynamics into flow matching allows motion tracking and generation to be learned jointly from the outset, rather than acquiring generative capabilities on top of a pretrained tracker. 
By formulating motion tracking as endpoint reconstruction, we learn a unified generative control policy directly from state-only motion demonstrations.
In this formulation, flow time bridges tracking and generation and keypoint masking enables sparse conditioning, while value bootstrapping and window continuation scale training to large datasets.
Trained in a single stage, our policy outperforms existing baselines in both motion tracking and sparse control, produces diverse unconditional motions robust to perturbations, and transfers to real-world VR teleoperation without fine-tuning.

\end{abstract}
\IEEEpeerreviewmaketitle

\input{Main/1Introduction}
\input{Main/2RelatedWorks}
\input{Main/3Background}
\input{Main/4Method}
\input{Main/5Result}
\input{Main/6Conclusion}



\clearpage
\bibliographystyle{plainnat}
\bibliography{Format/refs}


\end{document}

%% file: Main/1Introduction.tex
\section{Introduction}

Learning motor skills from large-scale human motion datasets has driven remarkable progress in humanoid whole-body control.
Recent universal motion trackers~\cite{luo2026sonic,ze2026twist2,qi2026humanoid,liao2026supermimic,ProtoMotions} can now reproduce a vast repertoire of agile, human-like motions with high fidelity.
However, deploying a tracker requires a dense, full-body reference specifying the exact motion to perform, 
whereas general-purpose humanoid control demands flexible generative capabilities to produce behaviors from diverse specifications, including full-body references, sparse keypoint targets, environmental observations such as terrain, or no specification at all.
Existing generalist controllers and behavior foundation models therefore build such capabilities on top of motion tracking, 
either by pairing a pretrained tracker with a separate generative planner~\cite{shi2026gpc} or by distilling an RL-based expert into a generative student~\cite{luo2024universal,tessler2024maskedmimic,wu2025uniphys,liao2026beyondmimic}.

While effective, both paradigms acquire capabilities in separate stages, a design we refer to as fragmented learning.
In hierarchical architectures, decoupling planning and control through an intermediate interface, such as explicit references or latent tokens, leaves each module seeing only part of the problem. Planners detached from physical execution can produce infeasible or out-of-distribution plans, while trackers blind to the task cannot correct deviations at the task level, creating a planning--execution gap.
Distillation bypasses this interface, yet introduces an expert--student transfer gap: in offline behavior cloning, covariate shift between expert and student state distributions degrades performance.
Prior works narrow these gaps through planner--tracker co-adaptation~\cite{xu2025parc}, on-policy distillation such as DAgger~\cite{tessler2024maskedmimic}, and residual RL~\cite{wu2026adapt}, but such alignment falls short in two ways.
First, it introduces extra training stages, each requiring its own rollouts or expert queries.
Second, these additional alignment stages do not necessarily eliminate the underlying mismatch: interface errors can persist when planning and execution are optimized separately, while the capabilities of a distilled student remain constrained by the supervision provided by its expert.
We therefore hypothesize that these gaps stem from fragmentation itself rather than insufficient alignment, 
and that a single policy learning tracking and generation under one objective can match or outperform dedicated trackers and multi-stage pipelines without any alignment stage.

Guided by this hypothesis, we propose a unified framework that integrates physics-based motion tracking directly into generative flow learning.
Our key insight is that motion tracking and motion generation need not be learned as separate capabilities. 
By embedding differentiable dynamics into flow matching~\cite{lee2026dynaflow}, the policy predicts actions whose physical rollout reconstructs the reference motion, so that the endpoint reconstruction objective of flow matching becomes a physics-based motion tracking objective. 
When the input is nearly clean ($t \approx 1$), the policy learns to track the reference motion; 
when the input is highly corrupted ($t \approx 0$), it learns to generate plausible motions.
Motion tracking and generation therefore emerge from a single learning objective, eliminating the need to first acquire motor skills and subsequently transfer them to a generative model. 
Furthermore, randomized keypoint masking allows the same policy to natively support full-body tracking, arbitrary sparse keypoint conditioning, and unconditional generation.
To extend this formulation to large-scale humanoid control, we incorporate value bootstrapping for long-horizon learning and window continuation to match training to on-policy state distributions, enabling a generalist controller to be trained in two days on a single GPU.

Our main contributions are summarized as follows:
\begin{itemize}
\item \textbf{Unified Tracking and Generative Control:}
We establish motion tracking and generation as two regimes of a single dynamics-embedded flow matching objective, enabling both to be learned jointly in one training stage.
We extend this formulation to large-scale humanoid control with value bootstrapping and window continuation.
\item \textbf{Flexible Multi-Mode Control Interface:}
By selecting the flow time and keypoint mask, a single policy natively supports full-body tracking, arbitrary sparse keypoint conditioning, and unconditional generation.
\item \textbf{Competitive Performance without Cross-Stage Alignment:}
Our policy achieves competitive motion tracking and effective sparse keypoint control, while producing diverse unconditional motions robust to perturbations.
We further demonstrate its broader applicability through terrain-aware locomotion and real-world teleoperation.
\end{itemize}

%% file: Main/2RelatedWorks.tex
\section{Related Work}
\label{sec:related_work}

Scaling physics-based motion imitation to large motion corpora has produced universal motion trackers~\cite{luo2026sonic,ze2026twist2,qi2026humanoid,liao2026supermimic,ProtoMotions},
but their reliance on dense full-body references limits them as general-purpose controllers.
To control humanoids from sparse or absent specifications, most generative controllers build on a pretrained tracker in multiple stages:
hierarchical methods pair it with a kinematic generator~\cite{luo2026sonic,xu2025parc} or a latent skill prior~\cite{luo2024universal,shi2026gpc},
risking a planning--execution gap, while distillation methods transfer the expert into a generative student~\cite{tessler2024maskedmimic,wu2025uniphys,wu2026adapt,liao2026beyondmimic},
requiring dataset aggregation or online RL to close the expert--student gap.
ScaleBFM~\cite{zeng2026scalebfm} trains a single RL policy over a fixed set of masked tracking modes,
but remains a conditional tracker rather than a generative model.
Differentiable physics, from simulators~\cite{xu2022accelerated,ren2023diffmimic} or learned world models~\cite{fussell2021supertrack,yao2022controlvae},
has made locomotion~\cite{kim2026differentiable} and large-scale motion tracking~\cite{liao2026supermimic} sample-efficient,
and DynaFlow~\cite{lee2026dynaflow} embedded it into flow matching for physically consistent generation, without scaling to a generalist controller.
We unify motion tracking and generation within a dynamics-embedded flow matching objective by interpreting tracking as low-noise reconstruction, and scale this formulation to large datasets through value bootstrapping and window continuation.

%% file: Main/4Method.tex
\section{Preliminaries}
\label{sec:prelim}

\noindent\textbf{Problem formulation.}
We learn a humanoid control policy from a state-only dataset $\mathcal{D}$ of reference motions.
The state $s$ comprises the base pose, joint positions, and their velocities,
and the action $a$ sets PD joint targets, with dynamics $s_{k+1}=f(s_k,a_k)$.
Every $H=5$ control steps, given the current state $s_0=s$ and a task condition $c$,
the policy generates the next motion $S=(s_1,\ldots,s_H)$ following $p(S\mid s,c)$
while remaining realizable under $f$.

\vspace{3pt}
\noindent\textbf{Dynamics-embedded flow matching.}
Flow matching~\cite{lipman2022flow} learns a velocity field $u_\theta$ that transports a prior
$X_0\sim\mathcal{N}(0,I)$ to data $X_1\sim p(S\mid s,c)$ along the interpolation
$X_t=(1-t)X_0+tX_1$, where $t\in[0,1]$ is the flow time, and samples by integrating $u_\theta$ from $t=0$ to $1$.
With $x$-prediction~\cite{li2026back}, the network predicts the clean motion $\hat{X}_1$
(hats denote predicted quantities), and the velocity is recovered as $u_\theta=(\hat{X}_1-X_t)/(1-t)$.
Such a motion is purely kinematic, so executing it requires a separate controller.

DynaFlow~\cite{lee2026dynaflow} embeds the differentiable dynamics into this prediction.
An action-chunking policy $\pi_\theta$ outputs $H$ actions $\hat{A}=(\hat{a}_0,\ldots,\hat{a}_{H-1})$, and $\hat{X}_1=(\hat{s}_1,\ldots,\hat{s}_H)$
is obtained by rolling them out from $s$ through $\mathcal{F}$, the $H$-step composition of $f$.
The policy is trained by backpropagating through $\mathcal{F}$ to minimize the weighted reconstruction loss:
\begin{equation}
    \thickmuskip=3mu \medmuskip=3mu \thinmuskip=2mu
    \hat{X}_1=\mathcal{F}(s,\pi_\theta(X_t,s,c,t)),\ 
    \mathcal{L}=\mathbb{E}_{t,X_0,X_1}\!\big[\|\hat{X}_1-X_1\|_W^2\big].
    \label{eq:dynaflow_loss}
\end{equation}
Every generated motion is thus executable by construction,
and the policy directly outputs the actions that realize it.

\section{Method}
\label{sec:method}


\subsection{Unifying Motion Tracking and Generation}
\label{ssec:endpoint}
During training, the endpoint target is a reference segment $X_1=S^{\mathrm{ref}}$,
and Eq.~\eqref{eq:dynaflow_loss} trains the policy to output actions whose physical rollout reconstructs $S^{\mathrm{ref}}$.
The flow time $t$ controls only how much of $S^{\mathrm{ref}}$ is visible in the noisy input $X_t=(1-t)X_0+tS^{\mathrm{ref}}$,
spanning two regimes:

\noindent\emph{Tracking regime ($t\to 1$).}
As $X_t$ approaches $S^{\mathrm{ref}}$, the full reference segment is given directly to the policy,
so minimizing Eq.~\eqref{eq:dynaflow_loss} trains $\pi_\theta$ to produce 
actions
that accurately track $S^{\mathrm{ref}}$.

\noindent\emph{Generative regime ($t\in [0,1)$).}
As $t$ decreases toward $0$, $X_t$ loses information about $S^{\mathrm{ref}}$ and approaches pure noise,
forcing $\pi_\theta$ to infer the motion from $s$ and $c$ alone.
Training across $t\in[0,1)$ learns the velocity field required to sample multimodal behaviors by integrating from $t=0$ to $1$.

Since the supervision remains identical across all flow times,
tracking and generation are not separate learning tasks but two regimes of the same objective,
learned jointly in a single training stage by sampling $t\sim\mathcal{U}(0,1)$.


\subsection{Sparse Conditioning via Keypoint Masking}
\label{ssec:condition}
While a dense reference enters through $X_t$, sparse task specifications enter through the condition $c$.
Specifically, $c=(m\odot y,\,m)$ consists of keypoint targets $y$, the positions and velocities
of body sites (e.g., pelvis, head, hands, and feet) 0.14\,s ahead in the robot's egocentric frame,
and a binary mask $m$ indicating which sites are specified.
During training, each site is independently masked with probability $p_{\mathrm{drop}}$,
so the policy learns to reconstruct the whole-body motion from any subset of targets, including the empty set.
This per-site masking extends condition dropout for classifier-free guidance~\cite{ho2022classifier}
to individual targets, and the same interface accommodates other conditions such as depth observations.

\subsection{Scaling Dynamics-Embedded Flow Matching to Long-Horizon Control}
\label{ssec:scaling}
While Eq.~\eqref{eq:dynaflow_loss} embeds dynamics into generative learning,
supervising a single action chunk does not ensure stable long-horizon execution in humanoid whole-body control.
Because humanoids are dynamically unstable, a policy can accurately reconstruct a short reference segment
yet enter a state with poor balance or momentum, making subsequent motions difficult to realize.
Moreover, initializing every rollout from a reference state prevents the policy
from experiencing accumulated closed-loop deviations.
We address these limitations with value bootstrapping and window continuation, respectively.

\vspace{3pt}
\noindent\textbf{Value Bootstrapping.}
Starting from $\hat{s}_0=s$, we roll out $n=4$ consecutive chunks,
each from the last state of its predecessor:
the chunk starting at step $k\in\{0,H,\ldots,(n-1)H\}$ yields
$(\hat{s}_{k+1},\ldots,\hat{s}_{k+H})=\mathcal{F}\big(\hat{s}_k,\pi_\theta(X_t,\hat{s}_k,c,t)\big)$,
where $X_t$ and $c$ are built from the corresponding reference segment with a shared $t$.
Along the resulting $N=nH$ states, we define the per-step cost
$\ell_k=\|\hat{s}_{k+1}-s^{\mathrm{ref}}_{k+1}\|_W^2+\ell_k^{\mathrm{aux}}$,
where $\ell_k^{\mathrm{aux}}$ comprises body-position tracking terms and regularizers
on torque, foot slip, and action smoothness.
To account for execution beyond the rollout, we bootstrap with a value function
$V_k=V_\psi(\hat{s}_k,S^{\mathrm{ref}}_k)$ that predicts the future cost given the upcoming reference,
through a truncated $\lambda$-return~\cite{xu2022accelerated}
with discount $\gamma$ and mixing weight $\lambda$:
\begin{equation}
    G^\lambda_k=\ell_k+\gamma\big[(1-\lambda)V_{k+1}+\lambda G^\lambda_{k+1}\big],
    \quad G^\lambda_N=V_N.
    \label{eq:lambda_return}
\end{equation}
The policy minimizes $G^\lambda_0$ through the differentiable dynamics, while $V_\psi$ fits the $\lambda$-return.

To maintain closed-loop responsiveness with a short execution horizon $H$ while incorporating long-horizon foresight,
we detach the action predictions of subsequent chunks from the computational graph
and backpropagate their costs and values through the dynamics solely to the first chunk.
This avoids the computational overhead of differentiating through repeated policy evaluations
while still training the policy over a lookahead horizon extending beyond its execution horizon.




\vspace{3pt}
\noindent\textbf{Window Continuation.}
Since initializing every rollout from a reference state creates a mismatch between training and deployment state distributions,
we carry the final state of each rollout forward as the initial state of the next rollout
while advancing the corresponding reference window.
Resets occur only upon termination, at the end of a motion clip, or after a maximum duration,
with restart points drawn by return-based adaptive sampling~\cite{liao2026supermimic}.
Both the policy and the value function are thus trained on states visited during execution,
allowing the policy not only to reconstruct reference motions from nominal states
but also to recover from its own accumulated deviations.

\subsection{Multi-Mode Control Interface}
\label{ssec:interface}
At deployment, control modes are selected by two inputs: the initial flow time $t_0$, 
which sets $X_{t_0}=(1-t_0)X_0+t_0S^{\mathrm{ref}}$ and the keypoint mask $m$.
For full-body tracking, we set $t_0\approx1$ and activate all keypoint targets ($m=\mathbf{1}$), 
computed from $S^{\mathrm{ref}}$ via forward kinematics.
For conditional generation, we set $t_0=0$ and sample $X_0\sim\mathcal{N}(0,I)$ without a dense reference,
specifying only the desired targets in $m$; setting $m=\mathbf{0}$ gives unconditional generation.
When the task specification nearly determines the motion,
a single policy evaluation suffices and requires no dynamics model at inference.
When the condition becomes sparse or absent, the policy instead integrates the flow from $t_0=0$ to $1$ over several Euler steps,
computing each intermediate $\hat{X}_1$ with a forward dynamics model, which need not be differentiable, and executing only the final step's actions.





%% file: Main/5Result.tex
\section{Results}


\subsection{Experimental Setup}
\label{sec:exp_setup}
All controllers are evaluated on the same 29-DoF Unitree G1 model and 200\,Hz physics in MuJoCo MJX,
commanding joint targets at 50\,Hz with their own PD gains.

We use the official checkpoints for all baselines except the following.
SuperMimic is trained on BONES-SEED with its official implementation.
The distillation baselines are distilled from SONIC on BONES-SEED:
MaskedMimic~\cite{tessler2024maskedmimic} with offline behavior cloning (BC) and with DAgger,
and a co-diffusion policy that we implement following BeyondMimic~\cite{liao2026beyondmimic}.
Training data differ across methods, and several baselines use larger motion corpora than ours.
Our policy is trained on BONES-SEED, with LAFAN1 held out, for 2 days on a single NVIDIA RTX PRO 6000 GPU,
and all experiments use this single checkpoint without task-specific fine-tuning.


\subsection{Large-Scale Humanoid Motion Tracking}
\label{sec:exp_tracking}
We first investigate whether a unified generative policy can achieve motion tracking performance comparable to that of general motion trackers.
We compare against SONIC~\cite{luo2026sonic}, Humanoid-GPT~\cite{qi2026humanoid}, SuperMimic~\cite{liao2026supermimic}, ProtoMotions~\cite{ProtoMotions}, TWIST2~\cite{ze2026twist2}, and ScaleBFM~\cite{zeng2026scalebfm} in both its global and local modes.
To isolate the effect of our training components, we also ablate value bootstrapping and window continuation (Sec.~\ref{ssec:scaling}).
We evaluate on a randomly sampled 25\% subset of BONES-SEED (32{,}446 clips, 65.9\,h) and on LAFAN1 (40 clips, 2.5\,h), which is unseen by our policy.
We report the success rate (SR), the fraction of motions completed without a failure, together with the root-relative (MPJPE) and world-frame (G-MPJPE) body position errors.
We define a failure as when the base height or tilt deviates from the reference by more than 0.35\,m or $60^\circ$, respectively, after which the robot is reset to the reference.

\begin{table}[thb]
\centering
\setlength{\tabcolsep}{2.2pt}
\begin{tabular}{lc ccc ccc}
\toprule
& & \multicolumn{3}{c}{BONES-SEED} & \multicolumn{3}{c}{LAFAN1} \\
\cmidrule(lr){3-5}\cmidrule(lr){6-8}
Method &
Root &
{\scriptsize{SR$\uparrow$}} &
{\scriptsize{MPJPE$\downarrow$}} &
{\scriptsize{G-MPJPE$\downarrow$}} &
{\scriptsize{SR$\uparrow$}} &
{\scriptsize{MPJPE$\downarrow$}} &
{\scriptsize{G-MPJPE$\downarrow$}} \\
\midrule
SONIC           & \ding{55} & \seen 99.69 & \seen 25.2 & \seen 145.1 & \underline{67.5} & \underline{35.6} & 1938.6 \\
ScaleBFM-local  & \ding{55} & \seen\underline{99.84} & \seen 28.7 & \seen 173.9 & \seen\textbf{77.5} & \seen 36.2 & \seen 1575.7 \\
ScaleBFM-global & \ding{51} & \seen 99.79 & \seen 26.7 & \seen\underline{52.5} & \seen 45.0 & \seen 37.3 & \seen\underline{104.4} \\
Humanoid-GPT    & \ding{51} & 96.27 & 32.8 & 344.6 & \seen 57.5 & \seen 90.2 & \seen 2485.6 \\
SuperMimic      & \ding{55} & \seen 99.81 & \seen\underline{21.0} & \seen 138.3 & 65.0 & 36.6 & 1551.1 \\
ProtoMotions    & \ding{55} & \seen 95.61 & \seen 48.5 & \seen 508.9 & 7.5 & 62.5 & 1997.8 \\
TWIST2          & \ding{55} & 91.41 & 108.2 & 822.5 & 5.0 & 184.5 & 4046.2 \\
\midrule
\textbf{Ours}   & \ding{51} & \seen\textbf{99.85} & \seen\textbf{14.0} & \seen\textbf{30.1} & \underline{67.5} & \textbf{30.5} & \textbf{85.2} \\
\hspace{3pt}w/o value          & \ding{51} & \seen 97.58 & \seen 19.0 & \seen 449.7 & 17.5 & 37.1 & 563.3 \\
\hspace{3pt}w/o continuation   & \ding{51} & \seen 33.90 & \seen 81.6 & \seen 202.5 & 0.0 & 112.2 & 266.0 \\
\bottomrule
\end{tabular}
\caption{
Motion tracking on a 25\% subset of BONES-SEED and on LAFAN1.
SR in \%, errors in mm.
Root indicates whether the controller observes its world-frame root position.
Shaded cells denote datasets included in the training data.
}
\label{tab:tracking}
\vspace{-5pt}
\end{table}

As shown in Table~\ref{tab:tracking}, our policy achieves the best performance across all three metrics on BONES-SEED,
despite being trained on a smaller corpus (264\,h) than SONIC (611\,h) and ScaleBFM (567\,h).
On the unseen LAFAN1, it achieves the lowest MPJPE and G-MPJPE, even against methods trained on LAFAN1, with a competitive SR.

Removing value bootstrapping or window continuation sharply degrades tracking,
reducing SR to 97.6\% and 33.9\% on BONES-SEED and to 17.5\% and 0.0\% on LAFAN1, respectively,
which confirms that both are essential for long-horizon closed-loop execution.
These results demonstrate that a unified generative policy can match or outperform dedicated motion trackers and generalize beyond its training data, 
while also acquiring the generation capabilities evaluated next.
     





\subsection{Unconditional Motion Generation} 
\label{sec:exp_uncond}


Beyond motion tracking, we assess whether our policy serves as a behavior prior that captures the diverse behaviors in the dataset, through unconditional generation.
We mask all keypoint conditions and integrate the learned flow from Gaussian noise
with 1--5 Euler steps.
We compare against ARDY~\cite{zhao2026ardy} paired with the SONIC tracker, which either autoregressively extends its own plan (open-loop) or replans every 0.2\,s from the robot state (closed-loop), and a latent diffusion policy distilled from SONIC~\cite{liao2026beyondmimic}, 
across varying denoising steps.
Each controller performs 1{,}000 rollouts of 20\,s from the same standing pose, with and without a 3\,m/s horizontal velocity perturbation to the pelvis at 4\,s.



We quantify pose diversity while accounting for fidelity
to the dataset using \emph{coverage} and \emph{density}~\cite{naeem2020reliable}.
Coverage measures how broadly generated poses cover the data distribution, while density quantifies their overlap with neighborhoods of reference poses.
We compute both metrics on 100{,}000 poses each from the generated motions and BONES-SEED, represented by 12 body positions in the heading frame.


\begin{figure}[t]
    \centering
    \includegraphics[width=\columnwidth]{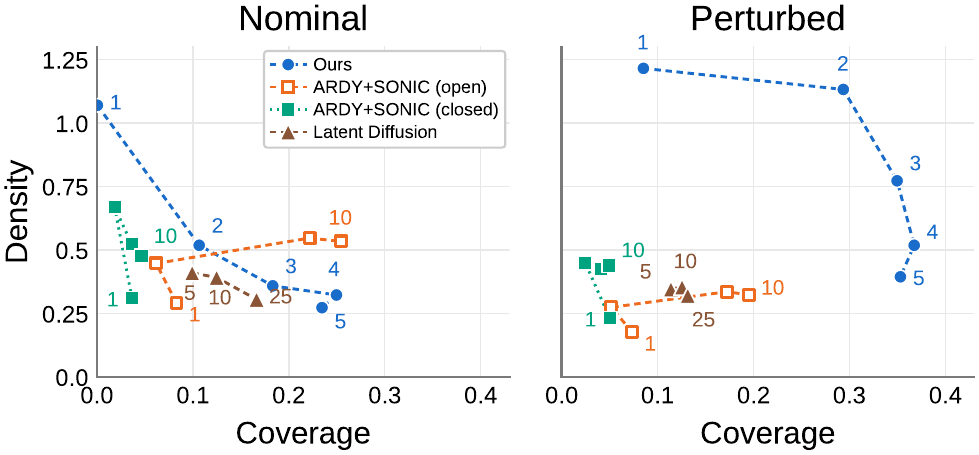}
    \vspace{-10pt}
    \caption{Coverage–density plots for unconditional motion generation under nominal (left) and perturbed (right) conditions.
    High coverage indicates that generated poses span more of the dataset, and high density indicates closer overlap with it.
    Numbers next to each point indicate the number of sampling steps.}
    \label{fig:uncond_dc}
    \vspace{-10pt}
\end{figure}

In the nominal setting, our policy attains coverage comparable to open-loop ARDY+SONIC (0.250 vs.\ 0.255),
whose diversity is not retained once generation is constrained by the actual robot state, with coverage dropping to 0.047 in closed-loop mode.
Under perturbation, the baselines fall in more than half of the rollouts,
and open-loop ARDY+SONIC loses both coverage and density, as the plan does not account for the perturbed robot state.
In contrast, our policy survives 99.8\% of the perturbed rollouts and achieves the highest coverage and density,
responding to pushes with recovery motions that remain close to the dataset.
The latent diffusion policy shows limited coverage under both conditions.
These results demonstrate that our unified framework yields a prior that captures the diverse behaviors in the dataset and remains intact under physical disturbances.

\definecolor{openC}{HTML}{F47230}
\definecolor{closedC}{HTML}{00B894}
\definecolor{oursC}{HTML}{257DE0}
\newcommand{\sq}[1]{\textcolor{#1}{\rule{0.55em}{0.55em}}\,}

\begin{table*}[t]
\centering
\begin{minipage}[c]{0.65\textwidth}
  \centering
  \setlength{\tabcolsep}{2.4pt}
  \resizebox{\ifdim\width>\linewidth\linewidth\else\width\fi}{!}{%
  \begin{tabular}{l ccc ccc cc}
  \toprule
  & \multicolumn{3}{c}{5-point} & \multicolumn{3}{c}{3-point} & \multicolumn{2}{c}{1-point} \\
  \cmidrule(lr){2-4}\cmidrule(lr){5-7}\cmidrule(lr){8-9}
  Method &
  {\scriptsize SR$\uparrow$} &
  {\scriptsize MPKPE$\downarrow$} &
  {\scriptsize G-MPKPE$\downarrow$} &
  {\scriptsize SR$\uparrow$} &
  {\scriptsize MPKPE$\downarrow$} &
  {\scriptsize G-MPKPE$\downarrow$} &
  {\scriptsize SR$\uparrow$} &
  {\scriptsize G-MPKPE$\downarrow$} \\
  \midrule
  \sq{openC}ARDY+SONIC (open)     & 98.51 & 48.6 & 183.4 & 95.11 & 52.0 & 292.6 & 93.65 & 263.7 \\
  \sq{closedC}ARDY+SONIC (closed) & 99.20 & 54.8 & 96.6 & 97.42 & 55.9 & 102.9 & 96.02 & 86.9 \\
  MaskedMimic (BC)     & 90.15 & 127.3 & 308.3 & 89.02 & 141.8 & 305.8 & 91.95 & 339.2 \\
  MaskedMimic (DAgger) & 99.43 & 56.7 & 147.0 & 99.28 & 64.0 & 169.6 & 98.20 & 162.4 \\
  ScaleBFM-local       & 99.83 & 43.8 & 170.0 & 99.57 & \underline{34.5} & 240.1 & 98.34 & 336.0 \\
  ScaleBFM-global      & \underline{99.84} & \underline{39.9} & \underline{49.7} & \underline{99.79} & 35.5 & \underline{58.1} & \underline{99.64} & \underline{54.1} \\
  \midrule
  \sq{oursC}\textbf{Ours} & \textbf{99.85} & \textbf{33.2} & \textbf{38.2} & \textbf{99.85} & \textbf{29.0} & \textbf{35.8} & \textbf{99.78} & \textbf{25.2} \\
  \bottomrule
  \end{tabular}}
\end{minipage}\hfill
\begin{minipage}[c]{0.32\textwidth}
  \centering
  \includegraphics[width=\linewidth]{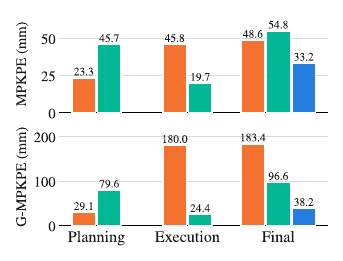}
\end{minipage}
\vspace{-7pt}
\caption{Sparse keypoint-conditioned generation on a 10\% subset of BONES-SEED.
\textbf{Left:} Overall performance.
MPKPE is pelvis-relative and thus undefined for 1-point conditioning.
SR in \%, errors in mm;
\textbf{Right:} Error decomposition of ARDY+SONIC under 5-point conditioning, with colors matching the table.
Planning: target vs.\ plan; Execution: plan vs.\ robot; Final: target vs.\ robot.}
\label{tab:sparse}
\vspace{-5pt}
\end{table*}

\subsection{Sparse Keypoint-Conditioned Generation}
\label{sec:exp_sparse}
%
%

We next evaluate whether our policy can generate whole-body motions from sparse keypoint specifications, 
and use this setting to examine the cross-stage gaps of multi-stage baselines.
Sparse conditioning is particularly informative because the targets only partially specify the motion, and how the unspecified degrees of freedom are completed directly affects overall performance.
We consider 5-point (pelvis, hands, and feet), 3-point (pelvis and hands), and 1-point (pelvis only) conditioning, with target trajectories extracted from a random 10\% subset of BONES-SEED,
and report SR together with the local and global mean per-keypoint position errors (MPKPE and G-MPKPE) over the conditioned keypoints.

We build two multi-stage baselines on the same expert, SONIC.
The hierarchical baseline is ARDY+SONIC in the open- and closed-loop modes as in Sec.~\ref{sec:exp_uncond}, with ARDY additionally conditioned on the keypoint targets.
The distillation baseline is a MaskedMimic~\cite{tessler2024maskedmimic} student trained with the official ProtoMotions implementation via offline behavior cloning (BC) or on-policy DAgger, with its goal bodies adapted to our keypoint sets.
We also include ScaleBFM in its corresponding modes (Root-and-End-Effector, Root-and-Hand, and Root).

\vspace{3pt}
\noindent\textbf{Sparse Conditioning Performance.}
As shown in Table~\ref{tab:sparse}, our policy achieves the best SR, MPKPE, and G-MPKPE across all conditioning levels.
In particular, as the specification becomes sparser, the baselines degrade in SR or global accuracy, whereas our policy maintains an SR above 99.7\% and widens its margin in G-MPKPE.
These results show that a single policy can follow sparse keypoint targets across varying levels of sparsity without a separate planner or distillation.

\vspace{3pt}
\noindent\textbf{Planning--Execution Gap.}
To analyze the interface bottleneck in hierarchical pipelines,
Table~\ref{tab:sparse} (right) decomposes the 5-point error of ARDY+SONIC into planning (target to plan), execution (plan to robot), and final (target to robot) errors.
In open-loop mode, the plan closely satisfies the condition, but since the planner never observes the robot, the tracker must absorb all deviations, yielding large execution errors.
Closed-loop replanning lets the tracker follow the plan closely, but reconciling the deviated state with the condition shifts the error to the planning stage, as in 3- and 1-point conditioning.
In both modes, the error thus arises at the interface, where the deviation must be resolved through a dense reference by modules that each see only part of the problem: the tracker never observes the sparse condition and cannot exploit its unspecified degrees of freedom, while the kinematic planner does not model the robot's dynamics.
Without such an interface, our policy achieves lower final errors than either mode.

\vspace{3pt}
\noindent\textbf{Expert--Student Transfer Gap.}
Trained via offline BC, MaskedMimic (BC) suffers a substantial drop in SR to about 90\% alongside large keypoint errors across all conditioning levels, reflecting covariate shift.
On-policy distillation with DAgger restores SR to 99.43\% under 5-point conditioning, 
yet still leaves higher keypoint errors than our policy while requiring an additional interactive training stage with the expert.
In contrast, our policy achieves 99.85\% SR with lower keypoint errors in a single training stage.

\subsection{Real-World Deployment and Additional Modalities}
\begin{figure}[t]
    \centering
    \includegraphics[width=\columnwidth]{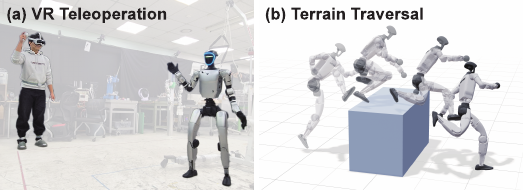}
    \caption{(a) Real-world deployment on the Unitree G1 via VR teleoperation.
    (b) Terrain-aware locomotion with depth conditioning.}
    \label{fig:ext}
    \vspace{-5pt}
\end{figure}

Finally, we demonstrate the broader applicability of our framework through hardware deployment and an additional conditioning modality, with results
shown in Fig.~\ref{fig:ext}.

\vspace{3pt}
\noindent\textbf{Real-World Teleoperation.}
We deploy our policy on Unitree G1 hardware for teleoperation, using a PICO VR system to stream the operator's head, pelvis, hand, and foot poses as 6-point targets.
Running at 50\,Hz without real-world fine-tuning, the policy successfully follows diverse motions, including walking, squatting, lunging, and waving.

\vspace{3pt}
\noindent\textbf{Terrain-Aware Locomotion.}
We further replace the keypoint condition with egocentric depth observations and train a separate policy on terrain-paired parkour motions from PARC~\cite{xu2025parc} using the same training objective.
The resulting policy traverses complex terrain without a motion reference, generating whole-body motions adapted to the upcoming terrain.




%% file: Main/6Conclusion.tex
\section{Conclusion} 
\label{sec:conclusion}


We presented a unified generative policy for humanoid whole-body control that establishes motion tracking and generation as two regimes of a single dynamics-embedded flow matching objective.
Trained in a single stage, one policy supports full-body tracking, sparse keypoint conditioning, and unconditional generation.
It matches dedicated generalist trackers while generalizing to unseen motions, maintains high behavioral coverage in unconditional generation even under physical perturbations, and outperforms hierarchical and distillation baselines under sparse conditioning without suffering from the planning--execution and expert--student gaps.
It also transfers to real-world teleoperation without fine-tuning.


%% file: Format/refs.bib
@inproceedings{lee2026dynaflow,
  title={Dynaflow: Dynamics-embedded flow matching for physically consistent motion generation from state-only demonstrations},
  author={Lee, Sowoo and Kang, Dongyun and Park, Jaehyun and Park, Hae-Won},
  booktitle={2026 IEEE International Conference on Robotics and Automation (ICRA)},
  pages={16624--16631},
  year={2026},
  organization={IEEE}
}

@article{zeng2026scalebfm,
  title={Scaling Behavior Foundation Model for Humanoid Robots},
  author={Zeng, Weishuai and Yin, Kangning and Niu, Xiaojie and Lu, Shunlin and Zhong, Weixiang and Chen, Jiahe and Jia, Feiyu and Chen, Xiao and Wang, Zirui and Xu, Furui and others},
  journal={arXiv preprint arXiv:2607.15163},
  year={2026}
}

@article{luo2026sonic,
  title={Sonic: Supersizing motion tracking for natural humanoid whole-body control},
  author={Luo, Zhengyi and Yuan, Ye and Wang, Tingwu and Li, Chenran and Casta{\~n}eda, Fernando and Chen, Sirui and Cao, Zi-Ang and Li, Jiefeng and Minor, David and Ben, Qingwei and others},
  journal={Science Robotics},
  volume={11},
  number={117},
  pages={eaed4592},
  year={2026},
  publisher={American Association for the Advancement of Science}
}

@article{qi2026humanoid,
  title={Humanoid-GPT: Scaling Data and Structure for Zero-Shot Motion Tracking},
  author={Qi, Zekun and Chen, Xuchuan and Liu, Dairu and Lin, Chenghuai and Lian, Yunrui and Liang, Sikai and Zhang, Zhikai and Guan, Yu and Wang, Jilong and Zhang, Wenyao and others},
  journal={arXiv preprint arXiv:2606.03985},
  year={2026}
}

@article{liao2026supermimic,
  title={SuperMimic: Scaling humanoid whole-body control with one differentiable world model},
  author={Liao, Qiayuan and Shao, Yiyang and Long, Junfeng and Zakka, Kevin and Horowitz, Roberto and Abbeel, Pieter and Sreenath, Koushil},
  journal={arXiv preprint arXiv:2610.28480},
  year={2026}
}

@misc{ProtoMotions,
  title = {ProtoMotions3: An Open-source Framework for Humanoid Simulation and Control},
  author = {Tessler*, Chen and Jiang*, Yifeng and Peng, Xue Bin and Coumans, Erwin and Shi, Yi and Zhang, Haotian and Rempe, Davis and Chechik†, Gal and Fidler†, Sanja},
  year = {2025},
  publisher = {GitHub},
  journal = {GitHub repository}
}

@inproceedings{ze2026twist2,
  title={Twist2: Scalable, portable, and holistic humanoid data collection system},
  author={Ze, Yanjie and Zhao, Siheng and Wang, Weizhuo and Kanazawa, Angjoo and Duan, Rocky and Abbeel, Pieter and Shi, Guanya and Wu, Jiajun and Liu, C Karen},
  booktitle={2026 IEEE International Conference on Robotics and Automation (ICRA)},
  pages={15900--15907},
  year={2026},
  organization={IEEE}
}

@article{shi2026gpc,
  title={GPC: Large-Scale Generative Pretraining for Transferable Motor Control},
  author={Shi, Yi and Jiang, Yifeng and Tessler, Chen and Peng, Xue Bin},
  journal={arXiv preprint arXiv:2606.29148},
  year={2026}
}

@article{zhao2026ardy,
  title={ARDY: Autoregressive Diffusion with Hybrid Representation for Interactive Human Motion Generation},
  author={Zhao, Kaifeng and Petrovich, Mathis and Zhang, Haotian and Wang, Tingwu and Tang, Siyu and Rempe, Davis},
  journal={arXiv preprint arXiv:2607.08741},
  year={2026}
}

@article{tessler2024maskedmimic,
  title={Maskedmimic: Unified physics-based character control through masked motion inpainting},
  author={Tessler, Chen and Guo, Yunrong and Nabati, Ofir and Chechik, Gal and Peng, Xue Bin},
  journal={ACM Transactions On Graphics (TOG)},
  volume={43},
  number={6},
  pages={1--21},
  year={2024},
  publisher={ACM, New York, NY, USA}
}

@article{liao2026beyondmimic,
  title={Beyondmimic: From motion tracking to versatile humanoid control via guided diffusion},
  author={Liao, Qiayuan and Truong, Takara E and Huang, Xiaoyu and Gao, Yuman and Tevet, Guy and Sreenath, Koushil and Liu, C Karen},
  journal={Science Robotics},
  volume={11},
  number={117},
  pages={eadx8924},
  year={2026},
  publisher={American Association for the Advancement of Science}
}

@inproceedings{xu2025parc,
    author = {Xu, Michael and Shi, Yi and Yin, KangKang and Peng, Xue Bin},
    title = {PARC: Physics-based Augmentation with Reinforcement Learning for Character Controllers},
    year = {2025},
    booktitle={SIGGRAPH 2025 Conference Papers (SIGGRAPH '25 Conference Papers)}
}

@inproceedings{luo2024universal,
  title={Universal humanoid motion representations for physics-based control},
  author={Luo, Zhengyi and Cao, Jinkun and Merel, Josh and Winkler, Alexander and Huang, Jing and Kitani, Kris and Xu, Weipeng},
  booktitle={International Conference on Learning Representations},
  volume={2024},
  pages={56766--56782},
  year={2024}
}

@article{wu2026adapt,
  title={ADAPT: Agile Diffusion Action Priors for Robust and Steerable Online Text-Driven Humanoid Control},
  author={Wu, Yan and Li, Chenhao and Zhao, Kaifeng and Li, Gen and Hutter, Marco and Tang, Siyu},
  journal={arXiv preprint arXiv:2609.00677},
  year={2026}
}

@inproceedings{wu2025uniphys,
  title={Uniphys: Unified planner and controller with diffusion for flexible physics-based character control},
  author={Wu, Yan and Karunratanakul, Korrawe and Luo, Zhengyi and Tang, Siyu},
  booktitle={2025 IEEE/CVF International Conference on Computer Vision (ICCV)},
  pages={13214--13224},
  year={2025},
  organization={IEEE}
}

@article{fussell2021supertrack,
  title={Supertrack: Motion tracking for physically simulated characters using supervised learning},
  author={Fussell, Levi and Bergamin, Kevin and Holden, Daniel},
  journal={ACM Transactions on Graphics (TOG)},
  volume={40},
  number={6},
  pages={1--13},
  year={2021},
  publisher={ACM, New York, NY, USA}
}

@article{yao2022controlvae,
  title={Controlvae: Model-based learning of generative controllers for physics-based characters},
  author={Yao, Heyuan and Song, Zhenhua and Chen, Baoquan and Liu, Libin},
  journal={ACM Transactions on Graphics (TOG)},
  volume={41},
  number={6},
  pages={1--16},
  year={2022},
  publisher={ACM, New York, NY, USA}
}

@article{xu2022accelerated,
  title={Accelerated policy learning with parallel differentiable simulation},
  author={Xu, Jie and Makoviychuk, Viktor and Narang, Yashraj and Ramos, Fabio and Matusik, Wojciech and Garg, Animesh and Macklin, Miles},
  journal={arXiv preprint arXiv:2204.07137},
  year={2022}
}

@article{kim2026differentiable,
  title={Differentiable Contact Dynamics for Legged Locomotion: Policy Learning and Contact-Implicit Trajectory Optimization},
  author={Kim, Gijeong and Oh, Seungbin and Kang, Dongyun and Park, Hae-Won},
  journal={arXiv preprint arXiv:2610.35852},
  year={2026}
}

@article{ren2023diffmimic,
  title={Diffmimic: Efficient motion mimicking with differentiable physics},
  author={Ren, Jiawei and Yu, Cunjun and Chen, Siwei and Ma, Xiao and Pan, Liang and Liu, Ziwei},
  journal={arXiv preprint arXiv:2304.03274},
  year={2023}
}

@article{lipman2022flow,
  title={Flow matching for generative modeling},
  author={Lipman, Yaron and Chen, Ricky TQ and Ben-Hamu, Heli and Nickel, Maximilian and Le, Matt},
  journal={arXiv preprint arXiv:2210.02747},
  year={2022}
}

@inproceedings{li2026back,
  title={Back to basics: Let denoising generative models denoise},
  author={Li, Tianhong and He, Kaiming},
  booktitle={Proceedings of the IEEE/CVF Conference on Computer Vision and Pattern Recognition},
  pages={36115--36125},
  year={2026}
}

@article{ho2022classifier,
  title={Classifier-free diffusion guidance},
  author={Ho, Jonathan and Salimans, Tim},
  journal={arXiv preprint arXiv:2207.12598},
  year={2022}
}

@inproceedings{naeem2020reliable,
  title={Reliable fidelity and diversity metrics for generative models},
  author={Naeem, Muhammad Ferjad and Oh, Seong Joon and Uh, Youngjung and Choi, Yunjey and Yoo, Jaejun},
  booktitle={International conference on machine learning},
  pages={7176--7185},
  year={2020},
  organization={PMLR}
}
